\pdfoutput=1
\documentclass[conference]{IEEEtran}
\usepackage{times}
\usepackage[numbers]{natbib}
\usepackage{multicol}
\usepackage[bookmarks=true]{hyperref}
\hypersetup{hidelinks} %
\usepackage{amsmath,amssymb}
\usepackage{graphicx}
\usepackage{booktabs}
\usepackage{multirow}
\usepackage{xcolor}
\usepackage{tikz}
\usetikzlibrary{arrows.meta,positioning,calc}
\usepackage{pgfplots}
\pgfplotsset{compat=1.17}

\newcommand{\method}{AnyWM}
\newcommand{\prev}{DynaWM}
\newcommand{\bench}{Peekaboo}
\newcommand{\pizero}{$\pi_0$}
\newcommand{\pihalf}{$\pi_{0.5}$}

\ifdefined
\fi

\begin{document}

\title{\method: One World Model Reads Any VLA's\\ Trajectory to Anticipate Hidden Motion}

\author{\IEEEauthorblockN{Chongkei Chang and Zhidong Deng$^{*}$}
\IEEEauthorblockA{Department of Computer Science and Technology, THUAI, Tsinghua University, Beijing 100084, China}}

\maketitle
\begingroup
\renewcommand{\thefootnote}{*}
\footnotetext{Corresponding author: michael@tsinghua.edu.cn}
\endgroup

\begin{abstract}
When a ball rolls into a tunnel, a person does not wait for it to come out, but reaches for the exit. Vision-language-action (VLA) models, despite rapid progress in general-purpose manipulation, still struggle with such objects that keep moving while temporarily out of sight. The robot must infer the object's motion before it disappears, move in advance to where it will reappear, and grasp it the moment it does. We present \method, a standalone world model that enables any VLA to manipulate such objects without modifying the VLA. VLAs differ widely inside, yet the action trajectory they output is a language they all share. \method{} takes only this trajectory from the VLA, observes how the scene is evolving, and regenerates actions that account for where the object will be. At its core is our Trajectory Intent Decomposer, which reads from a trajectory what the VLA intends to do. Rather than learning a separate representation for each VLA, it breaks every trajectory into short motion segments and processes each with experts selected by the motion it contains, so that all VLAs share the same experts. A trajectory from an unseen VLA is then a new combination of familiar segments and can be understood without further training. For evaluation we design \bench, a benchmark of 33 tasks in which every target must pass through an occluder before it can be grasped. At each tuning extent, a single set of \method{} weights improves all six VLAs we evaluate. Average success rises from 52.9\% to 78.2\% for fully fine-tuned VLAs, and from 11.8\% to 72.0\% for VLAs that have barely been fine-tuned. \method{} also generalizes zero-shot to GR00T~N1.7, a VLA absent from its training, raising its success rate from 69.8\% to 78.0\%. With \method{}, a real robot sorts parcels on a conveyor with an average success rate of 76.7\%.
\end{abstract}

\IEEEpeerreviewmaketitle

\suppressfloats[t] %
\begin{figure}[t]
\centering
\newcommand{\tgrip}[3]{%
  \draw[line width=1.6pt, black!55] (#1,{#2+0.66}) -- (#1,{#2+0.4});
  \fill[black!70, rounded corners=0.5pt] ({#1-0.09},{#2+0.28}) rectangle ({#1+0.09},{#2+0.42});
  \draw[line width=1.0pt, black!70, line join=round] ({#1-#3},#2) -- ({#1-#3},{#2+0.3}) -- ({#1+#3},{#2+0.3}) -- ({#1+#3},#2);}
\newcommand{\tpanel}[2]{%
  \fill[black!6, rounded corners=1.5pt] (#1,#2) rectangle ++(3.05,1.42);
  \draw[black!45, line width=0.5pt] ({#1+0.1},{#2+0.28}) -- ({#1+2.95},{#2+0.28});
  \filldraw[fill=blue!22, draw=blue!45!black, line width=0.5pt] ({#1+1.0},{#2+0.28}) rectangle ({#1+2.0},{#2+0.72});}
\newcommand{\tball}[2]{\fill[red!75!black] (#1,#2) circle (0.105);}
\newcommand{\tghost}[2]{\draw[red!75!black, densely dashed, line width=0.5pt] (#1,#2) circle (0.105);}
\resizebox{\columnwidth}{!}{%
\begin{tikzpicture}[font=\scriptsize, >={Latex[length=1.5mm]},
  hd/.style={font=\scriptsize, text=black!75},
  vla/.style={draw=black!55, fill=gray!14, rounded corners=1.5pt, minimum width=17mm, minimum height=3.9mm, inner sep=1pt, font=\scriptsize},
  note/.style={font=\tiny, text=black!65, align=center}]

  \begin{scope}[xshift=-0.58cm]
  \node[hd] at (3.025,7.42) {target visible};
  \node[hd] at (6.275,7.42) {target hidden};
  \node[hd] at (9.525,7.42) {target reappears};
  \node[hd, align=right, anchor=east] at (1.38,6.43) {VLA\\alone};
  \node[hd, align=right, anchor=east] at (1.38,4.83) {\textbf{VLA +}\\\textbf{\method}};
  \draw[->, black!45] (1.5,3.98) -- (11.05,3.98) node[pos=0.5, below, note] {time};

  \tpanel{1.5}{5.72}  \tball{2.05}{6.105} \draw[->, red!75!black, line width=0.5pt] (2.2,6.105) -- (2.45,6.105); \tgrip{2.2}{6.42}{0.13}
  \tpanel{4.75}{5.72} \tghost{6.3}{6.105} \tgrip{5.6}{6.12}{0.13} \node[font=\scriptsize\bfseries, text=black!60] at (5.6,6.98) {?};
  \tpanel{8.0}{5.72}  \tball{10.75}{6.105} \draw[->, red!75!black, line width=0.5pt] (10.9,6.105) -- (11.02,6.105); \tgrip{10.2}{6.12}{0.13}
  \node[text=red!70!black, font=\small\bfseries] at (10.85,6.93) {$\times$};
  \node[note, anchor=west] at (8.05,6.98) {too late};

  \tpanel{1.5}{4.12}  \tball{2.05}{4.505} \draw[->, red!75!black, line width=0.5pt] (2.2,4.505) -- (2.45,4.505); \tgrip{2.2}{4.82}{0.13}
  \tpanel{4.75}{4.12} \tghost{6.3}{4.505} \draw[->, red!75!black, densely dotted, line width=0.5pt] (6.45,4.505) -- (6.88,4.505); \tgrip{7.0}{4.52}{0.13}
  \node[note, anchor=west] at (4.8,5.38) {already at the exit};
  \tpanel{8.0}{4.12}  \tball{10.25}{4.505} \tgrip{10.25}{4.4}{0.105}
  \node[text=green!45!black, font=\small\bfseries] at (10.85,5.33) {$\checkmark$};
  \node[note, anchor=west] at (8.05,5.38) {grasped};

  \end{scope}

  \node[vla] (v1) at (1.05,3.1)  {$\pi_0$};
  \node[vla] (v2) at (1.05,2.6)  {$\pi_{0.5}$};
  \node[vla] (v3) at (1.05,2.1)  {SmolVLA};
  \node[vla] (v4) at (1.05,1.6)  {X-VLA};
  \node[vla] (v5) at (1.05,1.1)  {Evo-1};
  \node[vla, draw=orange!85!black, fill=orange!12, densely dashed, line width=0.7pt] (v6) at (1.05,0.4) {GR00T N1.7};
  \node[note, anchor=west, text=orange!70!black] at (2.0,0.17) {never seen by \method{} (zero-shot)};
  \draw[black!45] (-0.05,3.33) -- (-0.17,3.33) -- (-0.17,0.87) -- (-0.05,0.87);
  \node[note, rotate=90] at (-0.4,2.1) {used to train \method};

  \draw[line width=0.7pt, blue!55!black]  plot[smooth] coordinates {(1.93,3.1) (2.7,3.22) (3.5,2.95) (4.3,2.72) (5.25,2.35)};
  \draw[line width=0.7pt, teal!70!black]  plot        coordinates {(1.93,2.6) (2.5,2.78) (3.1,2.5) (3.7,2.66) (4.4,2.36) (5.25,2.15)};
  \draw[line width=0.7pt, violet!70!black] plot[smooth, tension=1.3] coordinates {(1.93,2.1) (2.6,2.3) (3.3,1.98) (4.1,2.14) (5.25,1.95)};
  \draw[line width=0.7pt, green!40!black] plot        coordinates {(1.93,1.6) (2.4,1.5) (2.9,1.78) (3.5,1.52) (4.2,1.8) (5.25,1.75)};
  \draw[line width=0.7pt, brown!70!black] plot[smooth] coordinates {(1.93,1.1) (2.8,1.02) (3.6,1.3) (4.4,1.42) (5.25,1.55)};
  \draw[line width=0.8pt, orange!85!black, densely dashed] plot[smooth] coordinates {(1.93,0.4) (2.9,0.5) (3.8,0.95) (4.5,1.22) (5.25,1.35)};
  \node[note] at (3.55,3.55) {action trajectories, each in its own style};

  \node[draw=blue!60!black, fill=blue!10, line width=1.0pt, rounded corners=3pt, minimum width=26mm, minimum height=15mm, align=center] (wm) at (6.6,1.85) {\textbf{\method}\\[1pt]{\tiny one world model}\\[-1pt]{\tiny one set of weights}};
  \node[note] at (6.6,0.78) {also watches how the scene changes};
  \draw[->, black!45] (6.6,0.92) -- (6.6,1.08);

  \draw[->, line width=1.0pt, blue!60!black] (wm.east) -- (9.05,1.85) node[pos=0.5, above, note] {regenerated} node[pos=0.5, below, note] {trajectory};
  \node[draw=black!55, fill=gray!14, rounded corners=1.5pt, minimum width=15mm, minimum height=9mm] (rob) at (9.95,1.85) {robot};
\end{tikzpicture}%
}
\caption{One world model for any VLA. Top: a moving target disappears into a tunnel and must be grasped right after it reappears. A VLA alone aims at where the target was last seen and arrives too late, whereas with \method{} the gripper is already at the exit. Bottom: different VLAs output action trajectories in different styles. A single \method{} with one set of weights understands all of them, including a VLA that it has never seen.}
\label{fig:teaser}
\end{figure}
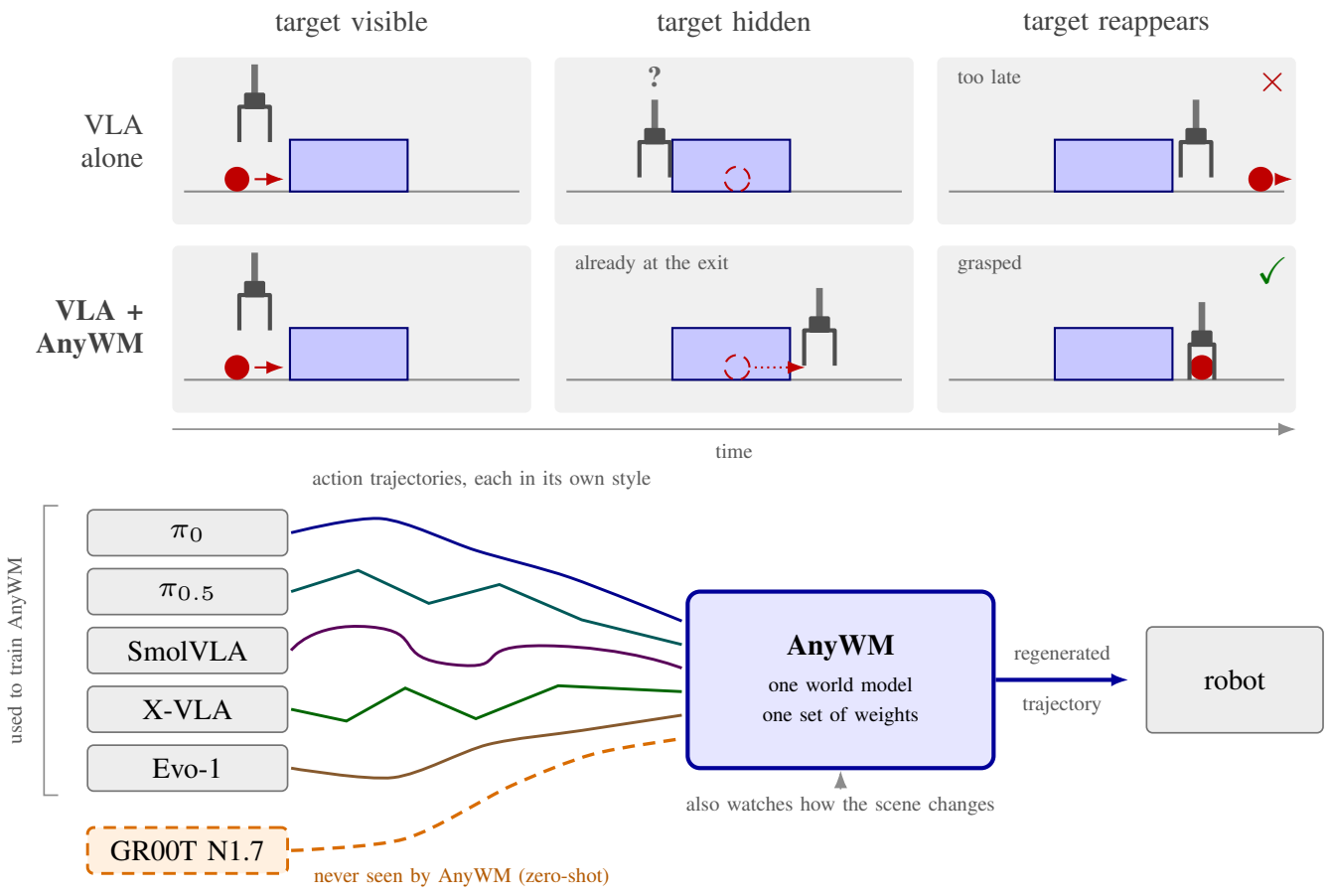

\section{Introduction}
\label{sec:intro}

When a ball rolls into a tunnel, a person does not wait for it to come out, but reaches for the exit. The ball is out of sight, yet the person knows roughly when and where it will reappear, because they watched how it was moving before it vanished. Such scenes are common outside the laboratory. On a sorting line, a parcel passes through a tunnel where no camera can see it and reappears in front of the robot, which has less than a second to pick it up. Vision-language-action (VLA) models have turned web-scale visual and language knowledge into general-purpose robot control \citep{brohan2023rt2,kim2024openvla,black2024pi0,pi05_2025,shukor2025smolvla,zheng2025xvla,lin2025evo1,bjorck2025gr00t}, but such scenes remain difficult for them. The robot must infer how the object is moving before it disappears, move to where it will reappear while it cannot be seen, and grasp it the moment it does.

One way forward is to build this ability into the VLA itself. Dynamics-aware VLAs train a dedicated policy with motion cues or continuous inference \citep{xie2026dynamicvla,fang2026domino}. World-model approaches predict future observations or latent states inside a particular policy \citep{wu2023gr1,cen2025worldvla,zheng2025flare}, or in the token space of one specific VLA \citep{syed2026ahead}. Other methods leave the VLA unchanged and refine or regenerate its actions, but train a separate model for every VLA \citep{yuan2025policydecorator,chang2026dynawm}. In each case the solution belongs to one VLA. New VLAs appear every few months, and the work has to be repeated for each of them. We ask instead whether one world model can provide this ability to any VLA, including a VLA that it has never seen. VLAs differ widely inside, yet the action trajectory they output is a language they all share. The trajectory already says much about what the VLA has understood, such as which object it is reaching for and from which direction. What it lacks is knowledge of how the scene is changing. We present \method, a standalone world model that supplies this knowledge (Fig.~\ref{fig:teaser}). \method{} takes only the trajectory from the VLA, observes how the scene is evolving through multi-view history, and regenerates actions that account for where the object will be.

The difficulty is that every VLA speaks this shared language in its own style. Even when two VLAs express the same intent, one moves more smoothly and the other takes larger steps, so a model that is used only to the styles of its training VLAs has little to rely on when a new VLA arrives. Our \emph{Trajectory Intent Decomposer} (TID) rests on a simple idea. Trajectories are like sentences. A new speaker says new sentences, but the words are the ones everybody uses. TID therefore reads a trajectory as a sequence of short motion segments, the words, rather than as a whole. In addition, \method{} receives the task as an \emph{instruction signature}, a code obtained by hashing the instruction without any language model, so that it can tell apart tasks whose trajectories look alike.

To evaluate this setting we design \bench, a simulation benchmark of 33 tasks in which every target must pass through an occluder before it can be grasped. At each of two tuning extents, fully fine-tuned and barely fine-tuned, a single set of \method{} weights improves all six VLAs we evaluate, which differ in architecture. Average success rises from 52.9\% to 78.2\% for fully fine-tuned VLAs and from 11.8\% to 72.0\% for barely fine-tuned ones. \method{} also transfers zero-shot to GR00T~N1.7, which is not used in its training, and raises its success rate from 69.8\% to 78.0\%. On a real robot that sorts parcels on a conveyor, SmolVLA with \method{} reaches an average success rate of 76.7\%.

In summary, our contributions are:
\begin{itemize}
\item We present \method, a standalone world model that helps a VLA manipulate moving objects that temporarily disappear from view, by anticipating where and when they will reappear. It understands the action trajectory of any VLA without modifying the VLA, so that a single set of weights improves all six VLAs we evaluate and transfers zero-shot to VLAs that were not used in its training.
\item We propose the Trajectory Intent Decomposer, the module of \method{} that reads the trajectory of a VLA. Whole trajectories differ in style from one VLA to another, but once cut into short segments they consist of the same simple motions. The decomposer therefore cuts a trajectory into short segments and processes each according to its motion rather than the VLA it came from, so that a trajectory from a new VLA is a new combination of familiar segments, and \method{} works with the new VLA zero-shot, without further training.
\item We design \bench, a benchmark for this setting, with 33 tasks. We record 1,650 demonstrations by human teleoperation, with 605k steps and 1.82M images, and build 3.03M samples that pair the trajectory of a VLA with the human demonstration. We will release them.
\end{itemize}

\section{Related Work}
\label{sec:related}

\textbf{VLA models and world models.} VLA models have grown from RT-2 and OpenVLA \citep{brohan2023rt2,kim2024openvla} into a diverse family, including \pizero{} and \pihalf{} \citep{black2024pi0,pi05_2025}, SmolVLA, X-VLA, Evo-1, and GR00T~N1 \citep{shukor2025smolvla,zheng2025xvla,lin2025evo1,bjorck2025gr00t}. They differ in backbone, tokenization, and action decoder, but on a given robot they all output a short action trajectory, often called an action chunk. \method{} builds on this common output rather than on any of their internals. Some world models predict in feature space rather than in pixels, such as V-JEPA~2 and~2.1 \citep{assran2025vjepa2,murlabadia2026vjepa21} and DINO-WM \citep{zhou2024dinowm}. \method{} follows this line. It captures scene dynamics with a predictive video encoder and decodes them directly into actions instead of rolling out future states.

\textbf{Combining VLAs and world models.} Many methods build such prediction into the policy. GR-1 predicts future frames together with actions \citep{wu2023gr1}, WorldVLA unifies image and action generation in one model \citep{cen2025worldvla}, and FLARE aligns policy features with latent embeddings of future observations \citep{zheng2025flare}. Closest to our work, AHEAD keeps the VLA frozen and attaches a motion-aware latent predictor, but it predicts future patch tokens in the feature space of that specific VLA \citep{syed2026ahead}. \prev{} regenerates the trajectory of a frozen VLA with a flow-matching generator conditioned on visual history, but trains separate weights for each VLA \citep{chang2026dynawm}. \method{} also regenerates the trajectory, and it does so with a single model that understands trajectories from any VLA, including a VLA it has never seen.

\textbf{Benchmarks with moving and occluded objects.} In most manipulation benchmarks, such as LIBERO \citep{liu2023libero}, objects move only when the robot moves them. Recent benchmarks address objects that move on their own, such as the Dynamic Object Manipulation benchmark of DynamicVLA \citep{xie2026dynamicvla} and DOMINO \citep{fang2026domino}, or what the robot cannot see, such as LIBERO-Occ with objects occluded by the scene \citep{li2026liberoocc}. \bench{} addresses the combination of the two, which has received little attention, with targets that keep moving while hidden and must be grasped right after they reappear.

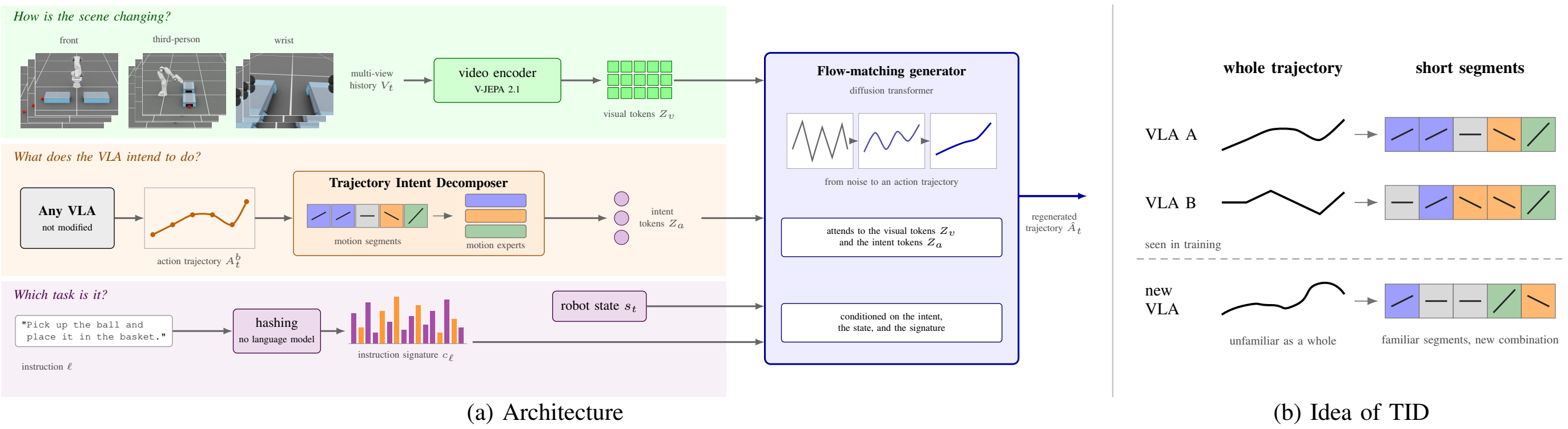
\begin{figure*}[t]
\centering
\newcommand{\aseg}[5]{%
  \filldraw[fill=#3, draw=black!55, line width=0.3pt] (#1,#2) rectangle ++(0.42,0.42);
  \draw[line width=0.6pt, black!85] ({#1+0.08},{#2+0.21+#4}) -- ({#1+0.34},{#2+0.21+#5});}
\newcommand{\abar}[3]{\fill[#3] (#1,0.52) rectangle ++(0.09,#2);}
\begin{minipage}[c]{0.695\textwidth}
\centering
\resizebox{\linewidth}{!}{%
\begin{tikzpicture}[font=\scriptsize, >={Latex[length=1.7mm]},
  img/.style={inner sep=0pt, draw=white, line width=0.6pt},
  lab/.style={font=\tiny, text=black!70, align=center},
  q/.style={font=\scriptsize\itshape, anchor=west},
  enc/.style={draw, rounded corners=2pt, align=center, inner sep=3pt, minimum height=8mm},
  flow/.style={->, line width=0.9pt, black!60}]

  \fill[green!7]  (-0.25,4.55) rectangle (12.9,6.95);
  \fill[orange!8] (-0.25,2.05) rectangle (12.9,4.45);
  \fill[violet!6] (-0.25,-0.15) rectangle (12.9,1.95);
  \node[q, text=green!35!black]  at (-0.15,6.75) {How is the scene changing?};
  \node[q, text=orange!55!black] at (-0.15,4.22) {What does the VLA intend to do?};
  \node[q, text=violet!60!black] at (-0.15,1.72) {Which task is it?};

  \node[img, anchor=south west] at (0.1,4.72)      {\includegraphics[width=1.5cm]{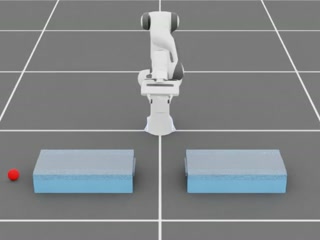}};
  \node[img, anchor=south west] at (0.1+0.13,4.84) {\includegraphics[width=1.5cm]{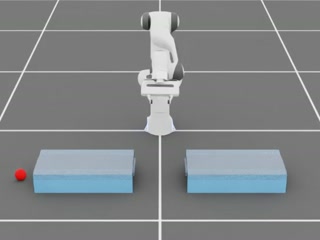}};
  \node[img, anchor=south west] at (0.1+0.26,4.96) {\includegraphics[width=1.5cm]{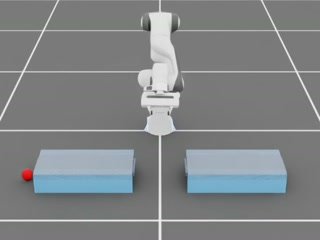}};
  \node[img, anchor=south west] at (2.05,4.72)      {\includegraphics[width=1.5cm]{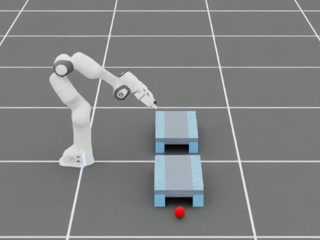}};
  \node[img, anchor=south west] at (2.05+0.13,4.84) {\includegraphics[width=1.5cm]{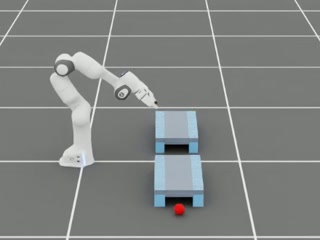}};
  \node[img, anchor=south west] at (2.05+0.26,4.96) {\includegraphics[width=1.5cm]{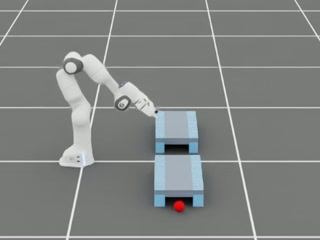}};
  \node[img, anchor=south west] at (4.0,4.72)      {\includegraphics[width=1.5cm]{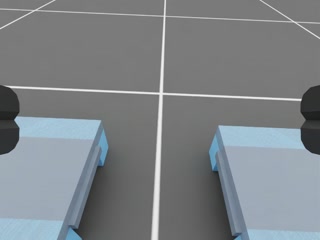}};
  \node[img, anchor=south west] at (4.0+0.13,4.84) {\includegraphics[width=1.5cm]{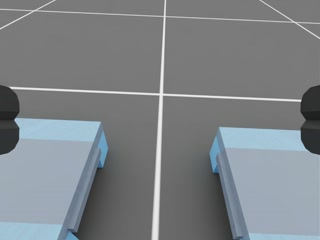}};
  \node[img, anchor=south west] at (4.0+0.26,4.96) {\includegraphics[width=1.5cm]{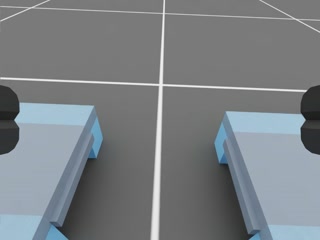}};
  \node[lab, anchor=west] at (5.95,5.6) {multi-view\\history $V_t$};
  \node[lab] at (0.98,6.33) {front};
  \node[lab] at (2.93,6.33) {third-person};
  \node[lab] at (4.88,6.33) {wrist};
  \node[enc, fill=green!18, draw=green!45!black, minimum width=23mm] (venc) at (8.75,5.6) {video encoder\\{\tiny V-JEPA 2.1}};
  \draw[flow] (7.05,5.6) -- (venc.west);
  \foreach \i in {0,...,4}{ \foreach \j in {0,...,2}{
      \filldraw[fill=green!45, draw=green!35!black, line width=0.25pt] ({10.75+0.24*\i},{5.27+0.24*\j}) rectangle ++(0.2,0.2); }}
  \draw[flow] (venc.east) -- (10.65,5.6);
  \node[lab] at (11.33,4.98) {visual tokens $Z_v$};

  \node[enc, fill=gray!15, minimum width=17mm, minimum height=11mm] (vla) at (0.95,3.1) {\textbf{Any VLA}\\{\tiny not modified}};
  \draw[black!35, line width=0.3pt] (2.35,2.55) rectangle (4.35,3.65);
  \draw[line width=0.9pt, orange!75!black] plot[smooth] coordinates {(2.5,2.8) (2.86,2.98) (3.22,3.16) (3.58,3.16) (3.94,2.98) (4.2,3.4)};
  \foreach \p in {(2.5,2.8),(2.86,2.98),(3.22,3.16),(3.58,3.16),(3.94,2.98),(4.2,3.4)}{ \fill[orange!75!black] \p circle (0.045); }
  \node[lab] at (3.35,2.33) {action trajectory $A^b_t$};
  \draw[flow] (vla.east) -- (2.35,3.1);
  \draw[rounded corners=2pt, draw=orange!60!black, fill=orange!14] (5.05,2.42) rectangle (9.6,3.95);
  \node[font=\scriptsize\bfseries] at (7.32,3.72) {Trajectory Intent Decomposer};
  \aseg{5.3}{2.93}{blue!38}{-0.07}{0.07}\aseg{5.74}{2.93}{blue!38}{-0.07}{0.07}\aseg{6.18}{2.93}{gray!30}{0}{0}\aseg{6.62}{2.93}{orange!55}{0.07}{-0.07}\aseg{7.06}{2.93}{green!45!black!35}{-0.14}{0.14}
  \node[lab] at (6.4,2.67) {motion segments};
  \draw[->, black!60] (7.58,3.14) -- (7.95,3.14);
  \foreach \c/\y in {blue!38/3.42, orange!55/3.14, green!45!black!35/2.86}{
    \node[draw=black!55, rounded corners=1pt, fill=\c, minimum width=11mm, minimum height=2.3mm, inner sep=0pt] at (8.72,\y) {}; }
  \node[lab] at (8.72,2.6) {motion experts};
  \draw[flow] (4.35,3.1) -- (5.05,3.1);
  \foreach \y in {2.75,3.1,3.45}{ \filldraw[fill=violet!25, draw=violet!60!black, line width=0.3pt] (11.0,\y) circle (0.13); }
  \draw[flow] (9.6,3.1) -- (10.75,3.1);
  \node[lab, anchor=west] at (11.2,3.1) {intent\\tokens $Z_a$};

  \node[draw=black!40, fill=white, rounded corners=1.5pt, align=left, font=\tiny\ttfamily, inner sep=3pt, anchor=west] (ins) at (0.0,1.05) {"Pick up the ball and\\ \ place it in the basket."};
  \node[lab, anchor=north west] at (0.0,0.6) {instruction $\ell$};
  \node[enc, fill=violet!14, draw=violet!55!black, minimum width=13mm] (hash) at (4.75,1.05) {hashing\\{\tiny no language model}};
  \draw[flow] (ins.east) -- (hash.west);
  \begin{scope}[shift={(6.1,0.3)}]
    \foreach \x/\h/\c in {0.00/0.55/violet!70, 0.13/0.3/orange!80, 0.26/0.75/violet!70, 0.39/0.2/violet!70, 0.52/0.6/orange!80, 0.65/0.4/violet!70,
                          0.78/0.85/orange!80, 0.91/0.25/violet!70, 1.04/0.5/violet!70, 1.17/0.7/orange!80, 1.30/0.35/violet!70, 1.43/0.6/violet!70,
                          1.56/0.2/orange!80, 1.69/0.8/violet!70, 1.82/0.45/orange!80, 1.95/0.3/violet!70}{ \abar{\x}{\h}{\c} }
    \draw[black!40, line width=0.3pt] (-0.05,0.52) -- (2.1,0.52);
  \end{scope}
  \draw[flow] (hash.east) -- (6.0,1.05);
  \node[lab] at (7.1,0.6) {instruction signature $c_\ell$};
  \node[enc, fill=violet!14, draw=violet!55!black, minimum width=17mm, minimum height=5.5mm, inner sep=2pt] (st) at (10.6,1.5) {robot state $s_t$};

  \draw[rounded corners=3pt, draw=blue!60!black, fill=blue!7, line width=0.9pt] (13.6,0.45) rectangle (18.2,6.1);
  \node[font=\scriptsize\bfseries, align=center] at (15.9,5.75) {Flow-matching generator};
  \node[lab] at (15.9,5.42) {diffusion transformer};
  \draw[black!35, line width=0.3pt, fill=white] (14.0,4.0) rectangle (15.2,5.0);
  \draw[line width=0.7pt, black!60] plot coordinates {(14.1,4.35) (14.28,4.85) (14.46,4.15) (14.64,4.75) (14.82,4.2) (15.0,4.8) (15.1,4.35)};
  \draw[black!35, line width=0.3pt, fill=white] (15.3,4.0) rectangle (16.5,5.0);
  \draw[line width=0.7pt, blue!50!black!70] plot[smooth] coordinates {(15.4,4.3) (15.6,4.65) (15.8,4.35) (16.0,4.67) (16.2,4.5) (16.4,4.8)};
  \draw[black!35, line width=0.3pt, fill=white] (16.6,4.0) rectangle (17.8,5.0);
  \draw[line width=0.9pt, blue!70!black] plot[smooth] coordinates {(16.7,4.25) (16.95,4.37) (17.2,4.47) (17.45,4.55) (17.7,4.83)};
  \draw[->, black!60] (15.2,4.5) -- (15.3,4.5);
  \draw[->, black!60] (16.5,4.5) -- (16.6,4.5);
  \node[lab] at (15.9,3.75) {from noise to an action trajectory};
  \node[draw=blue!40!black, fill=white, rounded corners=1.5pt, minimum width=40mm, minimum height=7mm, font=\tiny, align=center, inner sep=2pt] at (15.9,2.75) {attends to the visual tokens $Z_v$\\and the intent tokens $Z_a$};
  \node[draw=blue!40!black, fill=white, rounded corners=1.5pt, minimum width=40mm, minimum height=7mm, font=\tiny, align=center, inner sep=2pt] at (15.9,1.2) {conditioned on the intent,\\the state, and the signature};
  \draw[flow] (11.95,5.6) -- (13.6,5.6);
  \draw[flow] (12.45,3.1) -- (13.6,3.1);
  \draw[flow] (st.east) -- (13.6,1.5);
  \draw[flow] (8.3,0.85) -- (13.6,0.85);

  \draw[flow, line width=1.1pt, blue!60!black] (18.2,3.5) -- (19.45,3.5);
  \node[lab, anchor=north] at (18.85,3.32) {regenerated\\trajectory $\hat A_t$};
\end{tikzpicture}%
}
\end{minipage}\hfill{\color{black!25}\vrule width 0.4pt}\hfill
\begin{minipage}[c]{0.275\textwidth} %
\centering
\newcommand{\seg}[5]{%
  \filldraw[fill=#3, draw=black!55, line width=0.3pt] (#1,#2) rectangle ++(0.5,0.5);
  \draw[line width=0.7pt, black!85] ({#1+0.09},{#2+0.25+#4}) -- ({#1+0.41},{#2+0.25+#5});}
\newcommand{\sUp}[2]{\seg{#1}{#2}{blue!38}{-0.08}{0.08}}
\newcommand{\sFlat}[2]{\seg{#1}{#2}{gray!30}{0}{0}}
\newcommand{\sDown}[2]{\seg{#1}{#2}{orange!55}{0.08}{-0.08}}
\newcommand{\sSteep}[2]{\seg{#1}{#2}{green!45!black!35}{-0.17}{0.17}}
\newcommand{\sAll}[2]{%
  \filldraw[fill=white, draw=black!55, line width=0.3pt, densely dashed] (#1,#2) rectangle ++(0.5,0.5);
  \draw[line width=0.6pt, black!75] plot[smooth] coordinates {({#1+0.08},{#2+0.2}) ({#1+0.2},{#2+0.33}) ({#1+0.32},{#2+0.19}) ({#1+0.43},{#2+0.31})};}
\resizebox{\linewidth}{!}{%
\begin{tikzpicture}[font=\scriptsize, >={Latex[length=1.6mm]},
  ttl/.style={font=\scriptsize\bfseries, anchor=south, text height=1.6ex, text depth=0.5ex},
  note/.style={font=\tiny, text=black!70, align=center},
  expert/.style={draw=black!55, rounded corners=1.2pt, minimum width=17mm, minimum height=4.6mm, inner sep=1pt, font=\tiny},
  flow/.style={->, line width=1.1pt, black!45}]

  \node[ttl] at (2.0,3.95) {whole trajectory};
  \node[ttl] at (4.75,3.95) {short segments};
  \node[anchor=west] at (-0.15,3.25) {VLA A};
  \draw[line width=0.9pt] plot[smooth] coordinates {(1.1,3.02) (1.46,3.17) (1.82,3.32) (2.18,3.32) (2.54,3.17) (2.9,3.47)};
  \draw[->, black!55] (3.05,3.25) -- (3.4,3.25);
  \sUp{3.5}{3.0}\sUp{4.0}{3.0}\sFlat{4.5}{3.0}\sDown{5.0}{3.0}\sSteep{5.5}{3.0}
  \node[anchor=west] at (-0.15,2.25) {VLA B};
  \draw[line width=0.9pt] plot coordinates {(1.1,2.25) (1.46,2.25) (1.82,2.42) (2.18,2.25) (2.54,2.08) (2.9,2.4)};
  \draw[->, black!55] (3.05,2.25) -- (3.4,2.25);
  \sFlat{3.5}{2.0}\sUp{4.0}{2.0}\sDown{4.5}{2.0}\sDown{5.0}{2.0}\sSteep{5.5}{2.0}
  \node[note, anchor=west] at (-0.15,1.62) {seen in training};
  \draw[densely dashed, black!45] (-0.15,1.42) -- (6.1,1.42);
  \node[anchor=west, align=left] at (-0.15,0.8) {new\\VLA};
  \draw[line width=0.9pt] plot[smooth, tension=1.2] coordinates {(1.1,0.6) (1.46,0.74) (1.82,0.74) (2.18,0.74) (2.54,1.06) (2.9,0.9)};
  \draw[->, black!55] (3.05,0.8) -- (3.4,0.8);
  \sUp{3.5}{0.55}\sFlat{4.0}{0.55}\sFlat{4.5}{0.55}\sSteep{5.0}{0.55}\sDown{5.5}{0.55}
  \node[note] at (4.75,0.22) {familiar segments, new combination};
  \node[note] at (2.0,0.22) {unfamiliar as a whole};

\end{tikzpicture}%
}
\end{minipage}\\[2pt]
\begin{minipage}[t]{0.695\textwidth}\centering{\footnotesize (a) Architecture}\end{minipage}\hfill
\begin{minipage}[t]{0.275\textwidth}\centering{\footnotesize (b) Idea of TID}\end{minipage}
\caption{Architecture of \method. (a) Three branches answer three questions, and a flow-matching generator regenerates the trajectory from noise under their conditions. (b) Once cut into short segments, trajectories from different VLAs consist of the same simple motions, and a new VLA puts familiar segments together in a new way. Colors mark the kind of motion.}
\label{fig:arch}
\end{figure*}

\section{Method}
\label{sec:method}

\subsection{Problem Setting and Overview}
\label{sec:problem}

\textbf{Setting.} We consider tasks in which the target follows its own dynamics, is invisible in all camera views during an interval $[t_0,t_1]$, and must be grasped within a short window after $t_1$. At control step $t$, a VLA $\pi_b$ maps the current multi-view observation $o_t$, a language instruction $\ell$, and the robot state $s_t$ to an action trajectory
\begin{equation}
A^b_t=\pi_b(o_t,\ell,s_t)\in\mathbb{R}^{H\times D_a},
\end{equation}
where $H$ is the length of the trajectory and $D_a$ is the action dimension. Because $\pi_b$ sees only $o_t$, its trajectory aims at where the target appears now, and while the target is hidden it has no target to aim at.

\textbf{Goal.} We seek one world model $g_\theta$ that regenerates the trajectory,
\begin{equation}
\hat A_t=g_\theta\!\left(A^b_t,\;V_t,\;s_t,\;h(\ell)\right),
\label{eq:goal}
\end{equation}
where $V_t$ is a short multi-view video ending at $t$ and $h(\ell)$ is the instruction signature. $g_\theta$ takes only $A^b_t$ from the VLA, is not told which VLA produced it, and uses one $\theta$ for every VLA, including VLAs that were not used in its training.

\textbf{Overview.} Fig.~\ref{fig:arch} shows the architecture. A flow-matching diffusion transformer (DiT) \citep{peebles2023dit,lipman2023flow} generates $\hat A_t$ from Gaussian noise, conditioned on intent tokens from the VLA trajectory, visual tokens from multi-view history, the robot state, and the instruction signature. The VLA trajectory is a condition rather than the initial sample, so the output is not restricted to a small correction of it, and when the VLA aims at a location that the target has already left, \method{} can generate a different motion. We call \method{} an \emph{implicit} world model. It does not output future frames or states, and its anticipation is expressed through the actions it generates, since generating the right trajectory while the target is hidden requires anticipating when and where it will reappear. This differs from world models that roll out future states and plan with them \citep{assran2025vjepa2,zhou2024dinowm}, and is closer to implicit world modeling \citep{zheng2025flare}.

\subsection{Trajectory Intent Decomposer}
\label{sec:bam}

Trajectories from different VLAs differ in \emph{style}, for example in smoothness or step size. Since the style of a new VLA has never been seen, TID reads what motion a trajectory contains instead. Once a trajectory is cut into very short pieces, one action dimension at a time, each piece is a simple motion, such as a small move in one direction or the gripper starting to close, and all VLAs that control the same robot use these same motions. \emph{We therefore assume that a new VLA puts familiar pieces together in a new way, and does not bring new pieces.} TID follows this idea (Fig.~\ref{fig:arch}b) in three steps.

\textbf{Motion segments.} We scale every action dimension to the same range and cut its course over time into $P$ short segments, each of which becomes one token \citep{nie2023patchtst}. Such a small piece carries little of a VLA's style. Because a short segment cannot show the overall course of its dimension, we add one token per dimension that summarizes this course through its low-frequency components \citep{pertsch2025fast}.

\textbf{Relating the segments.} What a small move means depends on what comes before and after it and on what the other dimensions are doing. The tokens therefore exchange information through attention along time and across dimensions \citep{liu2024itransformer}, which works for any combination of segments, including combinations that no training VLA produced.

\textbf{Motion experts.} Different motions need different processing, but parameters reserved for each VLA would leave a new VLA with none, so TID lets the motion decide. Each block contains a group of small networks, which we call motion experts, and a router \citep{shazeer2017moe,deepseek2024v3}. For each token the router scores all $N$ experts, and the output is that of a shared expert plus those of the $K$ highest-scoring experts, weighted by their normalized scores. Because the router sees only the token and not the VLA it came from, similar motions go to the same experts whichever VLA they come from, and a trajectory from an unseen VLA becomes a new combination of segments that the experts already handle. Finally, TID summarizes all tokens into a small set of intent tokens $Z_a$, which describe what the VLA intends to do.

\subsection{Scene Dynamics from Multi-View History}
\label{sec:visual}

For each camera view we encode the most recent frames with a shared V-JEPA~2.1 encoder \citep{murlabadia2026vjepa21}, pretrained to predict in feature space, so that its features describe how the scene is changing. The tokens of all views, with a learned view embedding, form the visual tokens $Z_v$, which are not pooled so that the generator can attend to local motion. The encoder is trained end to end at a reduced learning rate.

\subsection{Instruction Signature}
\label{sec:sig}

\method{} does not receive the VLA's understanding of the instruction. While the target is hidden, the trajectories of two tasks that differ only in which object is grasped, or in which container receives which object, can be nearly identical, and the generator may override a correct choice made by the VLA. Understanding language again inside the world model would duplicate what the VLA already does, so we give the generator a \emph{signature} of the instruction instead. Without any learned component, we hash the words, the two-word and three-word phrases, and the position-tagged words of the instruction into a fixed-length vector $c_\ell=h(\ell)$ \citep{weinberger2009hashing}. Identical instructions receive identical signatures, a change of wording or word order changes the signature, and instructions that share more words and phrases have more similar signatures. The position-tagged words and three-word phrases separate instructions that use the same words in a different order, such as two tasks that swap the containers assigned to two objects. The signature is not meant to be decoded back into text. Understanding the instruction is left to the VLA. An MLP embeds $c_\ell$ for the generator.

\subsection{Training on Mixed VLAs}
\label{sec:train}

Each training VLA is run once over the demonstrations to cache its trajectory at every frame, so that training needs no VLA. A training sample pairs the video, state, and demonstrated trajectory of a frame with the cached trajectory of one VLA, and the pairs of all VLAs are shuffled and used once each. With $M$ training VLAs the model sees $M$ trajectories for the same frame and target, which teaches it to rely on what they have in common rather than on the style of one VLA.

\section{Experiments}
\label{sec:exp}

\subsection{The \bench{} Benchmark}
\label{sec:bench}

\begin{figure}[t]
\centering
\begin{minipage}[t]{0.495\columnwidth}
\centering
{\footnotesize\strut Base and Freefall}\\[1pt]
\includegraphics[width=0.49\linewidth]{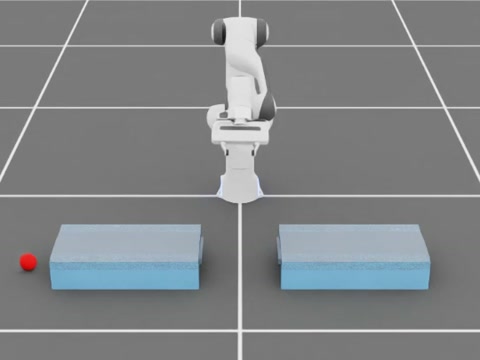}\hfill\includegraphics[width=0.49\linewidth]{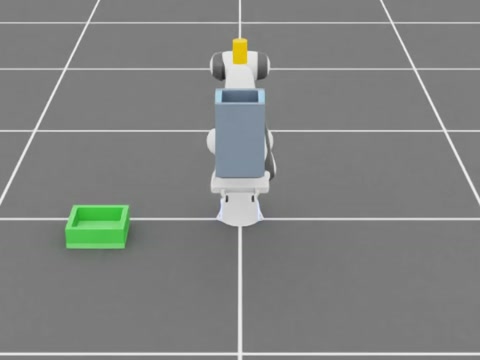}
\end{minipage}\hfill
\begin{minipage}[t]{0.495\columnwidth}
\centering
{\footnotesize\strut Object}\\[1pt]
\includegraphics[width=0.49\linewidth]{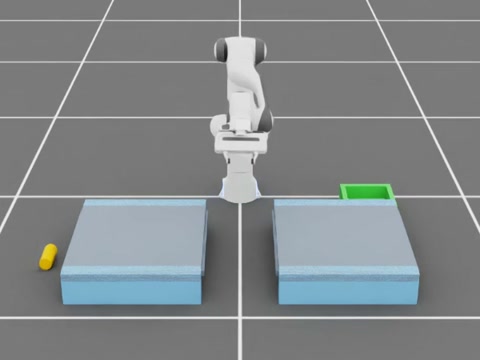}\hfill\includegraphics[width=0.49\linewidth]{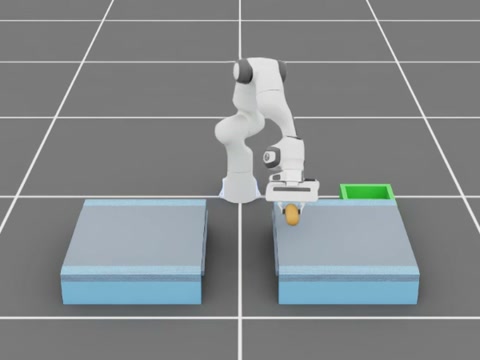}
\end{minipage}\\[5pt]
\begin{minipage}[t]{0.495\columnwidth}
\centering
{\footnotesize\strut Amount}\\[1pt]
\includegraphics[width=0.49\linewidth]{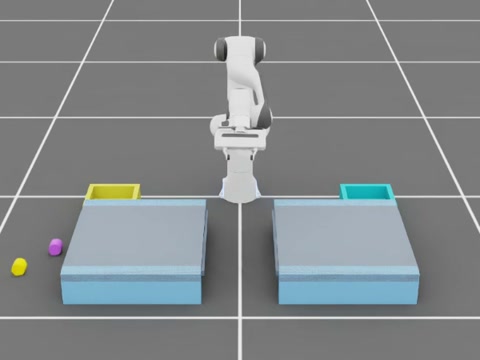}\hfill\includegraphics[width=0.49\linewidth]{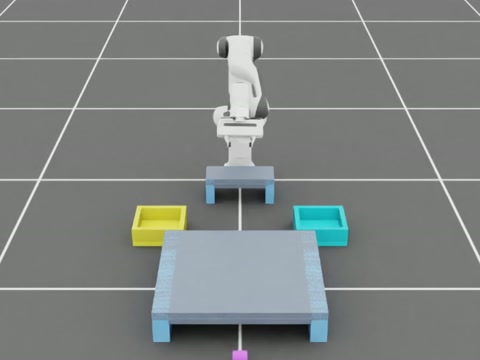}
\end{minipage}\hfill
\begin{minipage}[t]{0.495\columnwidth}
\centering
{\footnotesize\strut Speed}\\[1pt]
\includegraphics[width=0.49\linewidth]{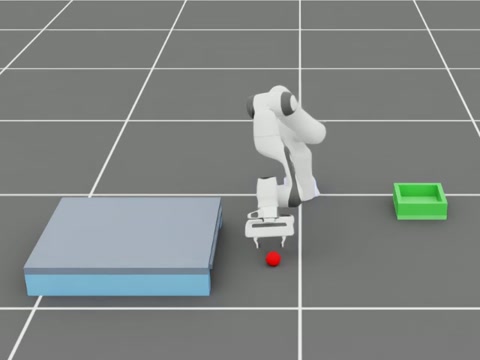}\hfill\includegraphics[width=0.49\linewidth]{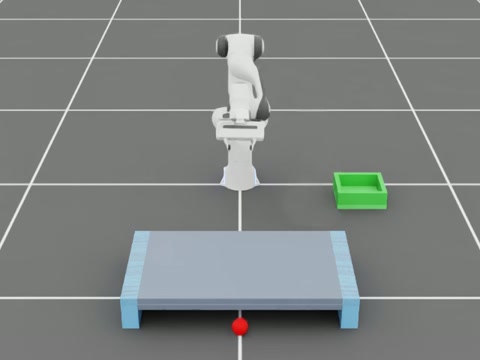}
\end{minipage}\\[5pt]
\begin{minipage}[t]{0.495\columnwidth}
\centering
{\footnotesize\strut Obstacle}\\[1pt]
\includegraphics[width=0.49\linewidth]{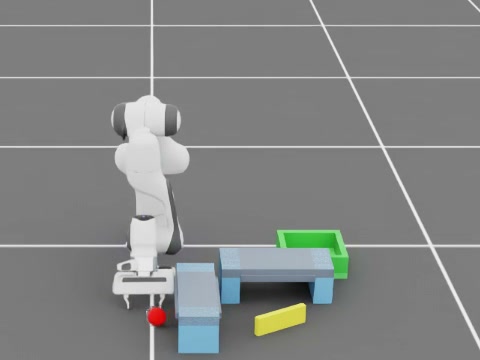}\hfill\includegraphics[width=0.49\linewidth]{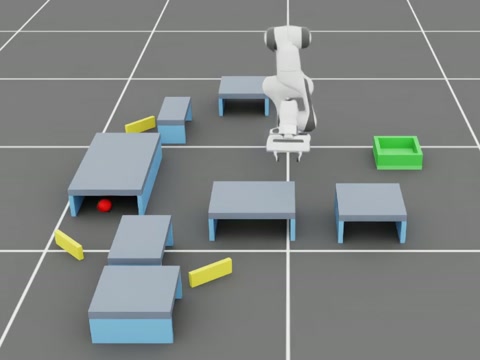}
\end{minipage}\hfill
\begin{minipage}[t]{0.495\columnwidth}
\centering
{\footnotesize\strut Memory (one episode)}\\[1pt]
\includegraphics[width=0.49\linewidth]{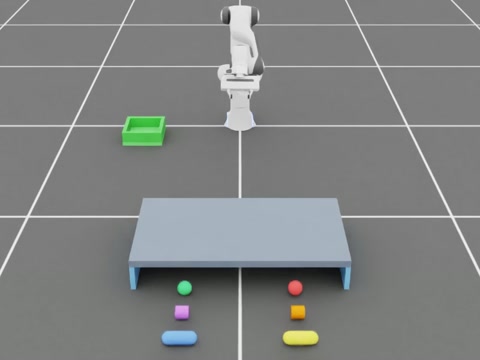}\hfill\includegraphics[width=0.49\linewidth]{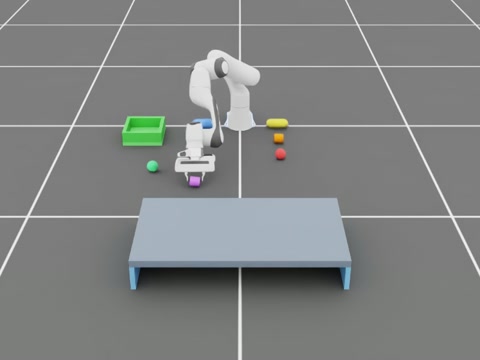}
\end{minipage}
\caption{Tasks of \bench. Every scene contains horizontal or vertical tunnels that hide the moving target before it can be grasped. Base and Freefall show one task each, Object, Amount, Speed, and Obstacle two tasks each, and Memory one episode before and after six objects pass through the tunnel.}
\label{fig:bench}
\end{figure}

\textbf{Design.} \bench{} is built in Isaac Lab \citep{mittal2025isaaclab} around one rule. \emph{In every task, the target is hidden from all cameras for part of its motion, and it must be grasped shortly after it reappears.} A Franka Panda arm with a gripper is observed by a front, a wrist, and a third-person camera. The occluders are solid tunnels that the arm cannot enter, so the robot has to wait for the target.

\begin{table}[t]
\centering
\caption{Success rate (\%) on \bench, averaged over 33 tasks. Up/Tie/Down counts the tasks whose success rate increases, is unchanged, or decreases with \method. $^\dagger$\,VLA not used to train \method.}
\label{tab:main}
\footnotesize
\setlength{\tabcolsep}{2.6pt}
\begin{tabular*}{\columnwidth}{@{\extracolsep{\fill}}llcccc@{}}
\toprule
Fine-tuning & VLA & Alone & + \method & Gain & Up/Tie/Down \\
\midrule
\multirow{7}{*}{Full}
 & \pizero            & 65.0 & 78.3 & +13.3 & 26/1/6 \\
 & \pihalf            & 61.8 & 76.1 & +14.3 & 28/1/4 \\
 & SmolVLA            & 62.7 & 74.9 & +12.2 & 26/1/6 \\
 & X-VLA              & 31.8 & 81.5 & +49.6 & 32/0/1 \\
 & Evo-1              & 26.4 & 80.7 & +54.2 & 32/0/1 \\
 & GR00T N1.7\smash{$^\dagger$} & 69.8 & 78.0 & +8.2 & 24/2/7 \\
 & \emph{Mean}        & 52.9 & 78.2 & +25.3 & \\
\midrule
\multirow{7}{*}{Barely}
 & \pizero            & 22.1 & 71.8 & +49.7 & 31/1/1 \\
 & \pihalf            & 19.4 & 70.7 & +51.3 & 32/0/1 \\
 & SmolVLA            & 13.5 & 67.3 & +53.8 & 33/0/0 \\
 & X-VLA              & 3.5  & 74.8 & +71.3 & 32/0/1 \\
 & Evo-1              & 1.7  & 74.1 & +72.4 & 33/0/0 \\
 & GR00T N1.7\smash{$^\dagger$} & 10.7 & 73.2 & +62.5 & 33/0/0 \\
 & \emph{Mean}        & 11.8 & 72.0 & +60.2 & \\
\bottomrule
\end{tabular*}
\end{table}

\begin{table}[t]
\centering
\caption{Success rate (\%) by task family, averaged over the six VLAs.}
\label{tab:family}
\footnotesize
\setlength{\tabcolsep}{2.2pt}
\begin{tabular*}{\columnwidth}{@{\extracolsep{\fill}}lcccccc@{}}
\toprule
 & \multicolumn{3}{c}{Fully fine-tuned VLAs} & \multicolumn{3}{c}{Barely fine-tuned VLAs} \\
\cmidrule(lr){2-4}\cmidrule(l){5-7}
Family (tasks) & Alone & + \method & Gain & Alone & + \method & Gain \\
\midrule
Base (2)     & 61.0 & 92.7 & +31.7 & 13.5 & 91.0 & +77.5 \\
Object (6)   & 71.6 & 88.8 & +17.2 & 22.1 & 90.8 & +68.7 \\
Amount (6)   & 52.2 & 75.2 & +23.1 & 5.7  & 63.8 & +58.1 \\
Speed (6)    & 41.2 & 71.1 & +29.9 & 12.6 & 70.2 & +57.7 \\
Obstacle (6) & 42.4 & 70.7 & +28.3 & 12.1 & 68.2 & +56.1 \\
Memory (6)   & 56.3 & 79.2 & +22.9 & 7.1  & 59.8 & +52.7 \\
Freefall (1) & 43.0 & 86.3 & +43.3 & 5.3  & 76.3 & +71.0 \\
\bottomrule
\end{tabular*}
\end{table}

\textbf{Task families.} Fig.~\ref{fig:bench} shows representative tasks of the seven families. In \emph{Base}, the target rolls sideways or toward the robot. \emph{Object} varies the color and shape of the target. \emph{Amount} requires placing two or three targets into the baskets named by the instruction. \emph{Speed} varies the speed and lateral drift of the target. \emph{Obstacle} changes the path of the target with deflectors and multiple tunnels. \emph{Memory} requires remembering the positions of multiple objects as they enter the tunnel to identify the target. \emph{Freefall} requires grasping a free-falling target the moment it drops out of a vertical tunnel.

\textbf{Protocol.} Every pair of model and task is evaluated for 50 episodes. The simulation keeps running while a model computes its actions, so the targets keep moving during inference, as on a real robot. \method{} adds about 70\,ms per query on one RTX PRO 6000 GPU. A VLA evaluated alone and the same VLA with \method{} differ only in whether the trajectory is regenerated.

\subsection{Setup}

\textbf{VLAs.} We use six VLAs with different backbones and action decoders, namely \pizero{} \citep{black2024pi0}, \pihalf{} \citep{pi05_2025}, SmolVLA \citep{shukor2025smolvla}, X-VLA \citep{zheng2025xvla}, Evo-1 \citep{lin2025evo1}, and GR00T~N1.7 from the GR00T~N1 family \citep{bjorck2025gr00t}. Each is fine-tuned on \bench{} end to end with its public recipe twice, once fully, to make it as good as possible, and once barely, to keep it close to its pretrained state.

\textbf{\method{} models.} For each tuning extent we train one \method{} with the trajectories of five VLAs, namely \pizero, \pihalf, SmolVLA, X-VLA, and Evo-1. GR00T is never used to train \method, so applying \method{} to GR00T is a zero-shot transfer to a new VLA.

\subsection{Comparison Experiments}

\begin{table}[t]
\centering
\caption{Ablation of the inputs of \method{} with fully fine-tuned \pizero. Success rate (\%) averaged over the 33 tasks.}
\label{tab:ablation}
\footnotesize
\begin{tabular*}{\columnwidth}{@{\extracolsep{\fill}\hspace{1.5em}}cccc@{\hspace{1.5em}}}
\toprule
 & VLA trajectory & Instruction signature & Avg. \\
\midrule
\pizero{} alone & & & 65.0 \\
\midrule
(a) & $\times$ & $\times$ & 64.8 \\
(b) & $\times$ & $\checkmark$ & 71.1 \\
(c) & $\checkmark$ & $\times$ & 72.7 \\
(d) & $\checkmark$ & $\checkmark$ & 78.3 \\
\bottomrule
\end{tabular*}
\end{table}

\begin{table}[t]
\centering
\caption{Further experiments. Success rate (\%) averaged over the 33 tasks.}
\label{tab:analysis}
\footnotesize
\setlength{\tabcolsep}{2.5pt}
\begin{tabular*}{\columnwidth}{@{\extracolsep{\fill}\hspace{3pt}}llc@{\hspace{3pt}}}
\toprule
 & Configuration & Avg. \\
\midrule
\multirow{3}{*}{\shortstack[l]{(a) Leaving one VLA out\\\quad\ (fully fine-tuned X-VLA)}}
 & X-VLA alone & 31.8 \\
 & + \method{} trained without X-VLA & 77.2 \\
 & + \method{} trained with X-VLA & 81.5 \\
\midrule
\multirow{3}{*}{\shortstack[l]{(b) Mamba trajectory encoder\\\quad\ (barely fine-tuned Evo-1)}}
 & Evo-1 alone & 1.7 \\
 & + \method{} with Mamba & 39.6 \\
 & + \method{} with TID & 74.1 \\
\bottomrule
\end{tabular*}
\end{table}

\textbf{Fully fine-tuned VLAs.} Table~\ref{tab:main} reports the main comparison. On their own, the six VLAs reach a mean of 52.9\%, so \bench{} remains difficult even after full fine-tuning. With \method{} the mean rises to 78.2\%, and every VLA improves on at least 24 of the 33 tasks.

\textbf{Barely fine-tuned VLAs.} On their own, these VLAs succeed in only 1.7\% to 22.1\% of the episodes, and \method{} raises them to between 67.3\% and 74.8\%. For every VLA, the barely fine-tuned model with \method{} does better than the fully fine-tuned model alone, for instance 71.8\% against 65.0\% for \pizero. This suggests that a short fine-tuning run can be sufficient when a VLA is used together with \method.

\textbf{Zero-shot transfer to a new VLA.} GR00T~N1.7 differs from the five training VLAs in backbone and action decoder, yet \method{} improves it at both tuning extents. Fully fine-tuned GR00T is the strongest of the six VLAs on its own, and its success rate still rises from 69.8\% to 78.0\%.

\textbf{Results by task family.} Every family gains at least 17 points for fully fine-tuned VLAs and at least 52 points for barely fine-tuned ones (Table~\ref{tab:family}). For fully fine-tuned VLAs the largest gains are on Freefall, Base, Speed, and Obstacle, where success depends on anticipating where and when the target can be grasped from the motion seen just before it disappears and just after it reappears.

\subsection{Ablation Studies}

\begin{figure}[t]
\centering
\setlength{\tabcolsep}{1pt}
\begin{tabular}{@{}cccc@{}}
\includegraphics[width=0.2425\columnwidth]{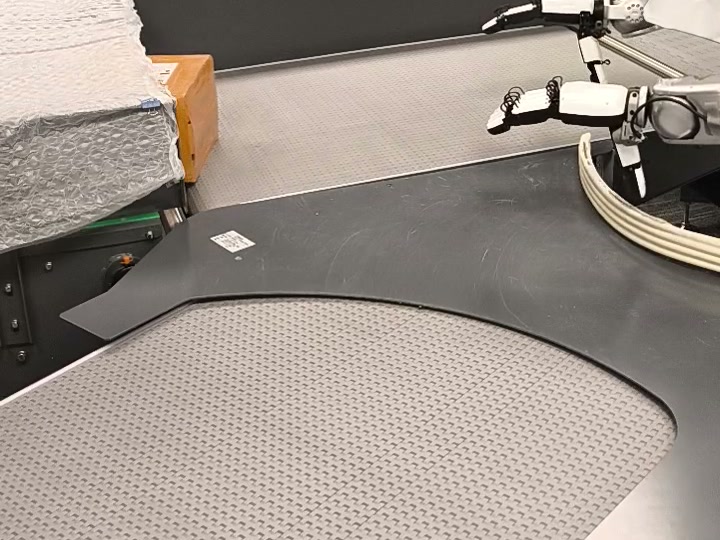} &
\includegraphics[width=0.2425\columnwidth]{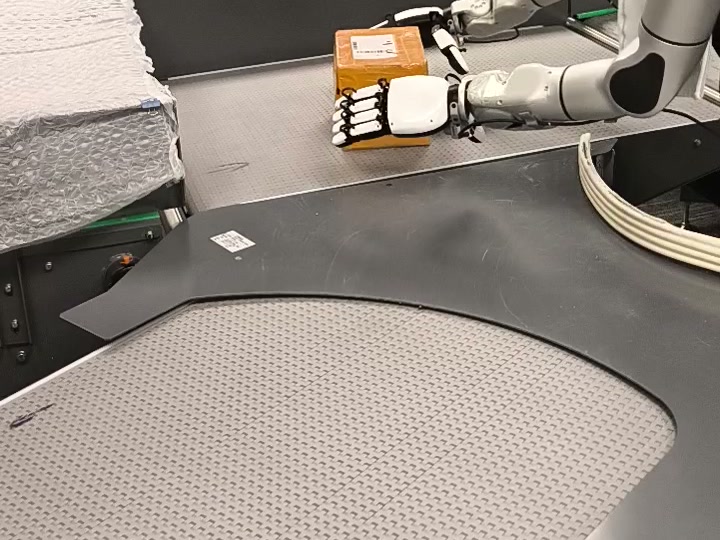} &
\includegraphics[width=0.2425\columnwidth]{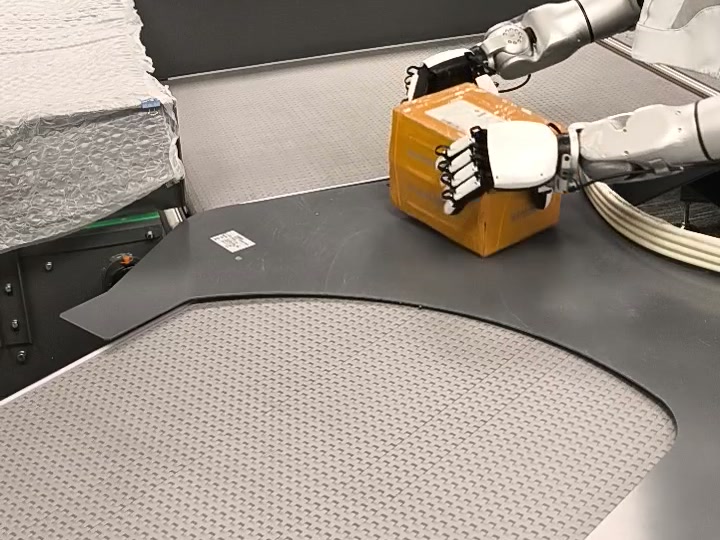} &
\includegraphics[width=0.2425\columnwidth]{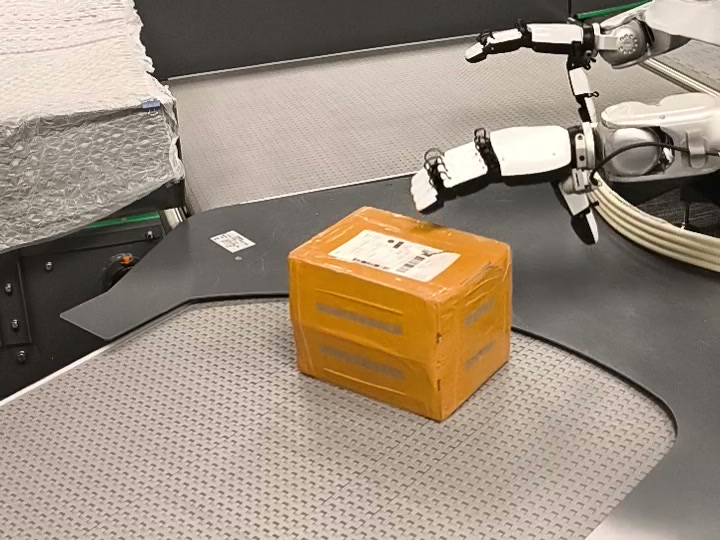}
\end{tabular}
\caption{Real-robot parcel sorting with \method. From left to right, the hand waits at the exit while the parcel is still hidden, grasps the parcel as it comes out of the tunnel, turns it, and places it on the second conveyor.}
\label{fig:real}
\end{figure}

\begin{table}[t]
\centering
\caption{Success rate (\%) of real-robot parcel sorting, with about 30 trials for each kind of parcel and each method.}
\label{tab:real}
\footnotesize
\begin{tabular*}{\columnwidth}{@{\extracolsep{\fill}\hspace{1.5em}}lcc@{\hspace{1.5em}}}
\toprule
Parcel & SmolVLA alone & SmolVLA + \method \\
\midrule
Large box & 30 & 80 \\
Small box & 20 & 70 \\
Soft parcel & 20 & 80 \\
\emph{Mean} & 23.3 & 76.7 \\
\bottomrule
\end{tabular*}
\end{table}

\textbf{Inputs of \method.} Replacing the trajectory of fully fine-tuned \pizero{} with uniform random noise over the action range at test time lowers the average success rate from 78.3\% to 71.1\% (row b of Table~\ref{tab:ablation}). \method{} therefore reads the trajectory of the VLA and benefits from it. The result with noise stays above the 65.0\% of \pizero{} alone, which shows that \method{} has also learned much about the tasks from the scene itself. A variant trained without the instruction signature reaches 72.7\% (row c), and removing both inputs gives 64.8\% (row a), about the same as \pizero{} alone. Each input recovers part of the gain, and only together do they bring the average to 78.3\%.

\textbf{Leaving one VLA out.} We train \method{} without X-VLA, using the remaining four fully fine-tuned VLAs, and evaluate it with X-VLA (Table~\ref{tab:analysis}a). Without having seen any trajectory from X-VLA, \method{} raises its average success rate from 31.8\% to 77.2\%, while the model that included X-VLA in its training reaches 81.5\%.

\textbf{A different trajectory encoder.} To see how much the design of the trajectory encoder matters, we modify \method{} by replacing TID with a more recent sequence encoder, a Mamba-based encoder \citep{lahoti2026mamba3}, rather than with a plain MLP or attention encoder. Mamba processes a trajectory step by step, which suits action trajectories, where each step is closely related to the one before it. Starting from 1.7\% for barely fine-tuned Evo-1 alone, the variant with Mamba reaches 39.6\% and \method{} with TID reaches 74.1\% (Table~\ref{tab:analysis}b).

\subsection{Real-Robot Experiment}

We test \method{} on a real robot that sorts parcels (Fig.~\ref{fig:real}). Parcels travel on a conveyor through a tunnel that hides them from the cameras, and when a parcel comes out, the robot must grasp it and place it on a second conveyor. We use large boxes, small boxes, and soft parcels. The robot is a Robotera~M7 with two dexterous hands and three cameras. Both SmolVLA and \method{} are fine-tuned on about six hours of demonstrations recorded on this robot. With \method{}, SmolVLA reaches an average success rate of 76.7\% over the three kinds of parcels (Table~\ref{tab:real}).

\section{Conclusion}
\label{sec:conclusion}

We presented \method, a standalone world model for moving objects that temporarily disappear from view. It helps a VLA anticipate where and when such an object will reappear, and manipulate it as soon as it does. \method{} takes only the action trajectory from the VLA, a language that all VLAs share, and regenerates the actions accordingly. Its Trajectory Intent Decomposer reads the motion in a trajectory rather than the style of the VLA, based on the idea that a new VLA puts familiar motion segments together in a new way. On the 33 tasks of our \bench{} benchmark, a single set of \method{} weights improves six VLAs at each of two tuning extents, raising their average success from 52.9\% to 78.2\% when fully fine-tuned and from 11.8\% to 72.0\% when barely fine-tuned, and transfers zero-shot to a VLA that was not used in its training. On a real robot, \method{} reaches an average success rate of 76.7\% in sorting parcels. We hope that \bench{} and the idea of understanding a VLA through its trajectory will be useful for future work on robots that must act on what they cannot currently see.

\section*{Acknowledgments}

This work was supported in part by the National Science Foundation of China (NSFC) under Grant Nos. 62676209 and 62176134, and by Beijing Municipal Science \& Technology Commission No. Z251100004625090.

\bibliographystyle{plainnat}
\bibliography{references}

\begin{thebibliography}{31}
\providecommand{\natexlab}[1]{#1}
\providecommand{\url}[1]{\texttt{#1}}
\expandafter\ifx\csname urlstyle\endcsname\relax
  \providecommand{\doi}[1]{doi: #1}\else
  \providecommand{\doi}{doi: \begingroup \urlstyle{rm}\Url}\fi

\bibitem[Assran et~al.(2025)Assran, Bardes, Fan, et~al.]{assran2025vjepa2}
Mido Assran, Adrien Bardes, David Fan, et~al.
\newblock {V-JEPA 2}: Self-supervised video models enable understanding, prediction and planning.
\newblock \emph{arXiv preprint arXiv:2506.09985}, 2025.

\bibitem[Black et~al.(2025{\natexlab{a}})Black, Brown, Darpinian, et~al.]{pi05_2025}
Kevin Black, Noah Brown, James Darpinian, et~al.
\newblock $\pi_{0.5}$: a vision-language-action model with open-world generalization.
\newblock In \emph{Conference on Robot Learning (CoRL)}, 2025{\natexlab{a}}.

\bibitem[Black et~al.(2025{\natexlab{b}})Black, Brown, Driess, et~al.]{black2024pi0}
Kevin Black, Noah Brown, Danny Driess, et~al.
\newblock $\pi_0$: A vision-language-action flow model for general robot control.
\newblock In \emph{Robotics: Science and Systems (RSS)}, 2025{\natexlab{b}}.

\bibitem[Brohan et~al.(2023)Brohan, Brown, Carbajal, et~al.]{brohan2023rt2}
Anthony Brohan, Noah Brown, Justice Carbajal, et~al.
\newblock {RT-2}: Vision-language-action models transfer web knowledge to robotic control.
\newblock In \emph{Conference on Robot Learning (CoRL)}, 2023.

\bibitem[Cen et~al.(2025)Cen, Yu, Yuan, et~al.]{cen2025worldvla}
Jun Cen, Chaohui Yu, Hangjie Yuan, et~al.
\newblock {WorldVLA}: Towards autoregressive action world model.
\newblock \emph{arXiv preprint arXiv:2506.21539}, 2025.

\bibitem[Chang and Deng(2026)]{chang2026dynawm}
Chongkei Chang and Zhidong Deng.
\newblock {DynaWM}: A base-{VLA}-guided world foundation model for moving-object manipulation.
\newblock \emph{arXiv preprint arXiv:2607.02604}, 2026.

\bibitem[{DeepSeek-AI}(2024)]{deepseek2024v3}
{DeepSeek-AI}.
\newblock {DeepSeek-V3} technical report.
\newblock \emph{arXiv preprint arXiv:2412.19437}, 2024.

\bibitem[Fang et~al.(2026)Fang, Li, Wang, et~al.]{fang2026domino}
Heng Fang, Shangru Li, Shuhan Wang, et~al.
\newblock Towards generalizable robotic manipulation in dynamic environments.
\newblock In \emph{European Conference on Computer Vision (ECCV)}, 2026.

\bibitem[Kim et~al.(2024)Kim, Pertsch, Karamcheti, et~al.]{kim2024openvla}
Moo~Jin Kim, Karl Pertsch, Siddharth Karamcheti, et~al.
\newblock {OpenVLA}: An open-source vision-language-action model.
\newblock In \emph{Conference on Robot Learning (CoRL)}, 2024.

\bibitem[Lahoti et~al.(2026)Lahoti, Li, Chen, et~al.]{lahoti2026mamba3}
Aakash Lahoti, Kevin~Y. Li, Berlin Chen, et~al.
\newblock {Mamba-3}: Improved sequence modeling using state space principles.
\newblock In \emph{International Conference on Learning Representations (ICLR)}, 2026.

\bibitem[Li et~al.(2026)Li, Zhang, Wang, et~al.]{li2026liberoocc}
Taishan Li, Jiwen Zhang, Siyuan Wang, et~al.
\newblock {LIBERO-Occ}: Evaluating and improving vision-language-action models under scene-induced occlusion via viewpoint imagination.
\newblock \emph{arXiv preprint arXiv:2606.10862}, 2026.

\bibitem[Lin et~al.(2026)Lin, Zhong, Du, et~al.]{lin2025evo1}
Tao Lin, Yilei Zhong, Yuxin Du, et~al.
\newblock {Evo-1}: Lightweight vision-language-action model with preserved semantic alignment.
\newblock In \emph{IEEE/CVF Conference on Computer Vision and Pattern Recognition (CVPR)}, 2026.

\bibitem[Lipman et~al.(2023)Lipman, Chen, Ben-Hamu, et~al.]{lipman2023flow}
Yaron Lipman, Ricky T.~Q. Chen, Heli Ben-Hamu, et~al.
\newblock Flow matching for generative modeling.
\newblock In \emph{International Conference on Learning Representations (ICLR)}, 2023.

\bibitem[Liu et~al.(2023)Liu, Zhu, Gao, et~al.]{liu2023libero}
Bo~Liu, Yifeng Zhu, Chongkai Gao, et~al.
\newblock {LIBERO}: Benchmarking knowledge transfer for lifelong robot learning.
\newblock In \emph{Advances in Neural Information Processing Systems (NeurIPS)}, 2023.

\bibitem[Liu et~al.(2024)Liu, Hu, Zhang, et~al.]{liu2024itransformer}
Yong Liu, Tengge Hu, Haoran Zhang, et~al.
\newblock {iTransformer}: Inverted transformers are effective for time series forecasting.
\newblock In \emph{International Conference on Learning Representations (ICLR)}, 2024.

\bibitem[Mur-Labadia et~al.(2026)Mur-Labadia, Muckley, Bar, et~al.]{murlabadia2026vjepa21}
Lorenzo Mur-Labadia, Matthew Muckley, Amir Bar, et~al.
\newblock {V-JEPA 2.1}: Unlocking dense features in video self-supervised learning.
\newblock \emph{arXiv preprint arXiv:2603.14482}, 2026.

\bibitem[Nie et~al.(2023)Nie, Nguyen, Sinthong, et~al.]{nie2023patchtst}
Yuqi Nie, Nam~H. Nguyen, Phanwadee Sinthong, et~al.
\newblock A time series is worth 64 words: Long-term forecasting with transformers.
\newblock In \emph{International Conference on Learning Representations (ICLR)}, 2023.

\bibitem[{NVIDIA} et~al.(2025{\natexlab{a}}){NVIDIA}, Bjorck, Casta{\~n}eda, et~al.]{bjorck2025gr00t}
{NVIDIA}, Johan Bjorck, Fernando Casta{\~n}eda, et~al.
\newblock {GR00T N1}: An open foundation model for generalist humanoid robots.
\newblock \emph{arXiv preprint arXiv:2503.14734}, 2025{\natexlab{a}}.

\bibitem[{NVIDIA} et~al.(2025{\natexlab{b}}){NVIDIA}, Mittal, Roth, et~al.]{mittal2025isaaclab}
{NVIDIA}, Mayank Mittal, Pascal Roth, et~al.
\newblock {Isaac Lab}: A {GPU}-accelerated simulation framework for multi-modal robot learning.
\newblock \emph{arXiv preprint arXiv:2511.04831}, 2025{\natexlab{b}}.

\bibitem[Peebles and Xie(2023)]{peebles2023dit}
William Peebles and Saining Xie.
\newblock Scalable diffusion models with transformers.
\newblock In \emph{IEEE/CVF International Conference on Computer Vision (ICCV)}, 2023.

\bibitem[Pertsch et~al.(2025)Pertsch, Stachowicz, Ichter, et~al.]{pertsch2025fast}
Karl Pertsch, Kyle Stachowicz, Brian Ichter, et~al.
\newblock {FAST}: Efficient action tokenization for vision-language-action models.
\newblock In \emph{Robotics: Science and Systems (RSS)}, 2025.

\bibitem[Shazeer et~al.(2017)Shazeer, Mirhoseini, Maziarz, et~al.]{shazeer2017moe}
Noam Shazeer, Azalia Mirhoseini, Krzysztof Maziarz, et~al.
\newblock Outrageously large neural networks: The sparsely-gated mixture-of-experts layer.
\newblock In \emph{International Conference on Learning Representations (ICLR)}, 2017.

\bibitem[Shukor et~al.(2025)Shukor, Aubakirova, Capuano, et~al.]{shukor2025smolvla}
Mustafa Shukor, Dana Aubakirova, Francesco Capuano, et~al.
\newblock {SmolVLA}: A vision-language-action model for affordable and efficient robotics.
\newblock \emph{arXiv preprint arXiv:2506.01844}, 2025.

\bibitem[Syed et~al.(2026)Syed, Jakobsson, Hao, et~al.]{syed2026ahead}
Shahram~Najam Syed, Arthur Jakobsson, Haoran Hao, et~al.
\newblock Intercepting the future: Latent-space predictive world model for dynamic {VLA} manipulation.
\newblock In \emph{Conference on Robot Learning (CoRL)}, 2026.

\bibitem[Weinberger et~al.(2009)Weinberger, Dasgupta, Langford, et~al.]{weinberger2009hashing}
Kilian Weinberger, Anirban Dasgupta, John Langford, et~al.
\newblock Feature hashing for large scale multitask learning.
\newblock In \emph{International Conference on Machine Learning (ICML)}, pages 1113--1120, 2009.

\bibitem[Wu et~al.(2024)Wu, Jing, Cheang, et~al.]{wu2023gr1}
Hongtao Wu, Ya~Jing, Chilam Cheang, et~al.
\newblock Unleashing large-scale video generative pre-training for visual robot manipulation.
\newblock In \emph{International Conference on Learning Representations (ICLR)}, 2024.

\bibitem[Xie et~al.(2026)Xie, Wen, Zheng, et~al.]{xie2026dynamicvla}
Haozhe Xie, Beichen Wen, Jiarui Zheng, et~al.
\newblock {DynamicVLA}: A vision-language-action model for dynamic object manipulation.
\newblock In \emph{Advances in Neural Information Processing Systems (NeurIPS)}, 2026.

\bibitem[Yuan et~al.(2025)Yuan, Mu, Tao, et~al.]{yuan2025policydecorator}
Xiu Yuan, Tongzhou Mu, Stone Tao, et~al.
\newblock {Policy Decorator}: Model-agnostic online refinement for large policy model.
\newblock In \emph{International Conference on Learning Representations (ICLR)}, 2025.

\bibitem[Zheng et~al.(2026)Zheng, Li, Wang, et~al.]{zheng2025xvla}
Jinliang Zheng, Jianxiong Li, Zhihao Wang, et~al.
\newblock {X-VLA}: Soft-prompted transformer as scalable cross-embodiment vision-language-action model.
\newblock In \emph{International Conference on Learning Representations (ICLR)}, 2026.

\bibitem[Zheng et~al.(2025)Zheng, Wang, Reed, et~al.]{zheng2025flare}
Ruijie Zheng, Jing Wang, Scott Reed, et~al.
\newblock {FLARE}: Robot learning with implicit world modeling.
\newblock In \emph{Conference on Robot Learning (CoRL)}, 2025.

\bibitem[Zhou et~al.(2025)Zhou, Pan, LeCun, et~al.]{zhou2024dinowm}
Gaoyue Zhou, Hengkai Pan, Yann LeCun, et~al.
\newblock {DINO-WM}: World models on pre-trained visual features enable zero-shot planning.
\newblock In \emph{International Conference on Machine Learning (ICML)}, 2025.

\end{thebibliography}

\end{document}